\documentclass{article}
\usepackage[dblblindworkshop,final]{neurips_2026}
\usepackage[utf8]{inputenc}
\usepackage[T1]{fontenc}
\usepackage{hyperref}
\usepackage{url}
\usepackage{booktabs}
\usepackage{amsfonts}
\usepackage{amsmath}
\usepackage{amsthm}
\usepackage{nicefrac}
\usepackage{microtype}
\usepackage{xcolor}
\usepackage{graphicx}

\newcommand{\gateup}{\texttt{gate\_up}}
\newcommand{\downproj}{\texttt{down\_proj}}
\newcommand{\method}{GLUQuant}

\workshoptitle{Diffusion Language Models: Foundations, Efficiency, and Reasoning}

\title{\method: Leveraging Expert Activation Geometry for 2-Bit Diffusion MoEs}

\author{Honjar Xing\\
  MIT\\
  \texttt{honjar@mit.edu}}

\newcommand{\methodbits}{2.02}
\newcommand{\methodbitsfull}{2.0227}
\newcommand{\modelbf}{50.502}
\newcommand{\modelq}{10.600}
\newcommand{\modelbfr}{50.5}
\newcommand{\modelqr}{10.6}
\newcommand{\expertbfr}{45.7}
\newcommand{\modelratio}{4.76}
\newcommand{\expertratio}{7.91}
\newcommand{\kernelspeedup}{1.76}
\newcommand{\dpplateau}{1.04}
\newcommand{\bareacc}{75.2}
\newcommand{\dponek}{91.6}
\newcommand{\guworst}{66.5}
\newcommand{\quipwins}{6}
\newcommand{\quiptasks}{8}
\newcommand{\quipmean}{3.1}
\newcommand{\quipbest}{9.3}
\newcommand{\quiplossa}{1.70}
\newcommand{\quiplossb}{0.27}
\newcommand{\gptqlo}{4.7}
\newcommand{\gptqhi}{26.0}
\newcommand{\parseddense}{92.9}
\newcommand{\parsedbare}{91.1}
\newcommand{\parsedours}{92.1}
\newcommand{\mixmin}{0.9}
\newcommand{\mixmax}{5.7}
\newcommand{\mixtasks}{8}
\newcommand{\mixbitgap}{0.26}
\newcommand{\mixtraffic}{63.9}
\newcommand{\mixnull}{66.6}

\newcommand{\llfloor}{2.48}
\newcommand{\llspeed}{1.06}
\newcommand{\llspeedlo}{1.59}
\newcommand{\dgfloorcross}{2.05}

\newcommand{\nativeobs}{5760}
\newcommand{\nativegap}{2.7}
\newcommand{\nativeslope}{9.56}
\newcommand{\nativefloorpct}{3.0}

\begin{document}
\maketitle

\begin{abstract}
Diffusion language models denoise a whole canvas of positions at once, and the largest open ones
are mixture-of-experts, which puts almost all of their weight in the expert tensors. In
DiffusionGemma-26B-A4B \citep{diffusiongemma2026report} they hold $90.4\,\%$ of the text
parameters and $\expertbfr$ of its $\modelbfr$\,GB, so the experts are the memory bottleneck and
thus quantising them is critical for model compression. That compression pays off up to a certain point. A
roofline over the positions a denoising step presents bounds the width worth quantising to, since
below it smaller tensors give no further speedup. For this model the bound is $2.07$ bits,
$26\times$ higher than for an autoregressive decode, so what a diffusion MoE needs is a good
two-bit quantiser. Our main finding is that those two bits should not be allocated evenly,
because the two matrices of a GLU expert read opposite activation geometry. \gateup{} reads a subspace shared by every expert in
its layer, while \downproj{} reads one private to each expert, overlapping no more than unrelated
random subspaces do. The GLU causes this and not the router, and the same split appears in an
autoregressive MoE. Shared structure is stored once per layer and private structure once per expert, so a
private direction takes three times the bits of a shared one. We thus propose \method{}, which gives each matrix
the basis its own geometry calls for and codes the residual with an $E_8$ nested lattice that
carries no side information at all. At $\methodbits$ bits and without fine-tuning it compresses
the experts $\expertratio\times$, brings the model to $\modelqr$\,GB, and runs the expert path
$\kernelspeedup\times$ faster than bf16. It beats $2$-bit GPTQ and expert-level mixed precision
on all $\quiptasks$ tasks we score and a distillation-free QuIP\# on $\quipwins$, at fewer bits
than any of them. On GSM8K it stays within $0.9\,\%$ of dense. The format stores no calibrated
state, so swapping the calibration corpus moves it $0.15$ points where GPTQ moves $11.15$.
\end{abstract}

\section{Introduction}

Diffusion language models (dLLMs) generate by denoising a whole canvas at once, every
position the model writes in one pass, which gives them bidirectional context and parallel
token production. The strongest open dLLMs
are now mixture-of-experts models, and they are large. DiffusionGemma-26B-A4B
\citep{diffusiongemma2026report} holds $25.251$\,B text parameters in $\modelbfr$\,GB of bf16
weights, more than a single consumer GPU holds. Sparsity does not rescue it. A denoising step
presents a whole canvas at once, and at $256$ positions the router reaches $77.65$ of the $128$
experts in a layer. Expert weights are $90.4\,\%$ of those parameters and $\expertbfr$ of
those $\modelbfr$\,GB, so that is what we quantise. We leave the rest in bf16.
This paper answers how far the experts should be pushed and where inside an expert
the bits should go.

\paragraph{The Target Width Is Set by the Model.}
Post-training quantisation has been pushed toward ever lower widths, below one bit in the recent
literature. That target comes from autoregressive decoding, where a step reads the weights to
emit a single token and weight traffic dominates latency all the way down. Weight quantisation
is helpful only while a matmul is bound by its weight read. A
one-line roofline (\S\ref{sec:budget}) turns that into a floor on useful bit width, and the
floor grows with the number of positions a step presents at once. One request to a dLLM already
puts a whole canvas through every expert matmul where an autoregressive step puts a single
token. Therefore the floor for a diffusion MoE sits near two bits without any batching, an order
of magnitude above an autoregressive decode. Figure~\ref{fig:floor} tests that prediction. The
packed kernel holds above $2.2\times$ from $16$ to $128$ positions, where the predicted floor
lies below the width we ship. It falls to $\kernelspeedup\times$ at the crossing and
$1.11\times$ a doubling past it. Below the floor the tensors keep shrinking, but the sub-one-bit widths the
autoregressive literature pursues give a diffusion MoE no speedup at all, so two bits is where it
should aim.

\paragraph{Opposite Activation Geometry in GLU Experts.}
General-purpose quantisers treat every matrix alike, and the MoE-aware ones allocate precision
across experts rather than within one, so neither line of work distinguishes an expert's two
matrices. Quantisation
error grows in proportion to the activation energy of the direction it
lands in, so what matters is which directions each matrix reads. \gateup{} reads a
low-dimensional subspace shared by every expert in its layer, which one per-layer basis of $22$
directions serves. \downproj{} reads a subspace private to each expert, overlapping no more
than two unrelated random subspaces do. We attribute this to the GLU
rather than to the router. \downproj{} consumes the post-GLU intermediate its own \gateup{}
produced, so its input geometry is built per expert before routing is involved, and feeding
twelve experts identical inputs reproduces the split. We measure it on two further MoEs, one
autoregressive, which rules out diffusion as the cause. A private basis is stored per expert rather than once per layer, so per rank it takes three times
the bits of a shared one.

\paragraph{\method.}
Our core idea is to give each matrix a basis specialised to its own input geometry. To set up our
quantisation, each expert row is
normalised, its norm kept exactly, then rotated for incoherence. \gateup{}'s basis is shared by the layer's $128$
experts and takes $0.002$ bits/weight per rank. \downproj{}'s is private and takes three
times that. We derive the storage of both, and \S\ref{sec:frontier} shows what two bits should hold: the
private basis at rank $2$, and nothing else.
However, a private basis fits in two bits only if the coder itself carries no side information. A
scalar quantiser at group $128$ needs $0.141$ bits/weight for side information alone. Therefore we code the residual with the nested lattice
$E_8/4E_8$ \citep{conway1999sphere}, one $16$-bit index per eight weights, exactly $2$ bits, no
group scales and no zero points. We decode those indices in a CUDA kernel that writes straight
into the tensor-core operand registers, so no dequantised copy is materialised.

We are not aware of prior work reporting opposite activation geometry in an expert's two
matrices, or quantising a diffusion MoE's experts below $2.5$ bits with measured speedup. What Equation~\ref{eq:floor} adds is the positions-per-step term, which separates
the two decoding regimes. On DiffusionGemma-26B-A4B
\method{} reaches $\methodbits$ bits with no fine-tuning and no re-quantisation between tasks,
compressing the expert tensors $\expertratio\times$ and the text model $\modelratio\times$. It
beats $2$-bit GPTQ on all $\quiptasks$ tasks we score, and a distillation-free QuIP\# on
$\quipwins$ of them at fewer bits.

\section{Related work}
\label{sec:related}

Post-training quantisation of LLMs runs from scalar methods with group scales
\citep{frantar2023optq,lin2024awq} through rotation-based incoherence processing
\citep{chee2023quip,tseng2024quipsharp,ashkboos2024quarot} to trellis-coded and
learned-codebook vector quantisation \citep{tseng2024qtip,egiazarian2024aqlm}, and for image diffusion models to
low-rank outlier absorption \citep{li2025svdquant}. Closest to this paper are MC-MoE
\citep{huang2025mcmoe}, which quantises MoE experts with mixed precision, and Quant-dLLM
\citep{zhang2026quantdllm}, which targets $2$-bit weights for dense diffusion LMs.

What is new here is where the target width comes from, together with a statement about MoE
structure that none of these methods is positioned to make. The two matrices of a GLU
\citep{shazeer2020glu} expert have opposite activation geometry, and therefore require opposite
treatment, and the two treatments differ in storage per rank. The rotation, the lattice and the
low-rank split are standard tools we build on. The
general-purpose quantisers do not model MoE structure at all. MC-MoE does, but it
allocates precision across experts, so an expert's two matrices are still treated alike.
Quant-dLLM targets dLLMs, but on dense models, where there is no expert structure to allocate
across, which is the allocation this paper argues against, so we run it. We take its
mechanism, scoring experts by importance and promoting the important ones, and apply it with
our own scalar quantiser at a matched budget; it is that allocation we compare against, not a
reproduction of their published system. We compare in addition against GPTQ, AWQ and QuIP\#,
the strongest published methods that apply at a fixed $2$-bit expert budget. We run each on this model ourselves and count its side information the same way we
count our own format's (Appendix~\ref{app:budget}).

Our QuIP\# comparison needs one qualification. QuIP\#, QTIP and AQLM \citep{tseng2024quipsharp,tseng2024qtip,egiazarian2024aqlm} each end with a
block-wise distillation step and we run none, so our bare incoherence-processing-plus-lattice
runs are a floor on what those methods achieve, and are labelled as such throughout.

\section{The Bit-Width Floor for Expert Matmuls}
\label{sec:budget}

A denoising step presents $N$ canvas positions to every dense matmul. An expert sees only the
rows routed to it. With top-$k$ routing and $E_{\text{distinct}}$ experts touched, the expert
matmul reads $E_{\text{distinct}}\,nK\,(b/8)$ weight bytes at $b$ bits per weight to
do $2Nk\,nK$ FLOPs, so its arithmetic intensity is
$I(b) = 16Nk/(b\,E_{\text{distinct}})$ FLOP/byte. Setting $I(b)$ equal to the machine's ridge point $I^{*}$
\citep{williams2009roofline} gives the width below which compression gives no further speedup.
The balance itself is standard. The part specific to a dLLM is $N$:
\begin{equation}
\boxed{\;b_{\text{floor}} \;=\; \frac{16\, N k}{E_{\text{distinct}}\, I^{*}}\;}
\label{eq:floor}
\end{equation}

We measure $E_{\text{distinct}}$ directly to decide where the floor
lands. Under this model's real routing a $256$-position canvas touches $77.65$ of $128$ experts
per layer, and a $16$-position one touches $39.35$ (uniform routing would give essentially all $128$, and
$82.4$ at $16$). The router is concentrated, so the count grows with the logarithm of the canvas, at $9.66$
experts per doubling
($R^2 = 0.996$, replicated on a second capture). That sublinearity puts the floor near two bits. Weight traffic per step grows far more slowly than the position count does.

The measured count has two caveats. It spans a trajectory rather than one step,
$\nativeobs$ observations per canvas. And it reads position subsets of one $256$-canvas run,
so we re-ran it natively at each canvas. The counts come out $\nativegap$ experts higher
throughout, the slope is $\nativeslope$ per doubling against $9.66$, and the floor moves by
$\nativefloorpct\,\%$. We carry the higher of the two, which is the conservative one for a
budget.

Equation~\ref{eq:floor} has two consequences for this model. First, the expert path is the
only part of a step on the memory side. It runs at
$26.4$\,FLOP/byte against an H200 ridge of $989/4.8 = 206$, while attention, the router and the
output head all see $256$ positions per matmul and are compute-bound. The expert path is also
where $90.4\,\%$ of the text parameters are. Therefore all of the gain from weight-only quantisation
comes from there.

Second, diffusion raises the floor by a factor of $26$ at batch one. Equation~\ref{eq:floor}
is linear in the positions a step presents, and that is what separates a denoising step from an
autoregressive decode. One user's one request already puts a whole canvas through every expert
matmul, where an AR model puts a single token. At canvas $256$ the floor is $\dgfloorcross$ bits for
DiffusionGemma against $0.08$ for an AR MoE decoding one token at a time.

Batching an AR model raises $N$ the same way, so a dLLM only arrives here sooner. Block-wise decoding moves it the other way. With a cache across blocks a step presents the
block instead of the canvas, and Equation~\ref{eq:floor} then gives $0.40$ bits at block $32$
and $0.66$ at block $64$. Both lie well below the canvas figure and well above the
autoregressive one, and we have measured neither. At the operating point this model runs we fix a budget of $2.07$
bits, $1\,\%$ above the floor.

\begin{figure}[t]
\centering
\includegraphics[width=0.62\linewidth]{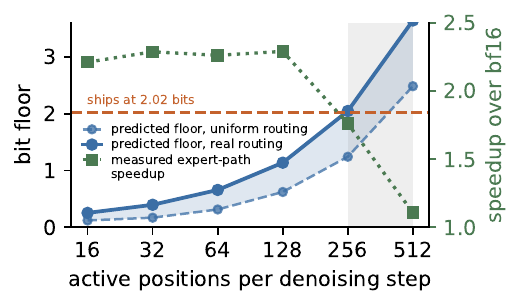}
\caption{Measured kernel speedup against the floor predicted by Equation~\ref{eq:floor}. $E_{\text{distinct}}$ is
measured over active-position subsets of this model's $256$-position canvas. The $512$ point
extrapolates the fitted curve. We draw two floors because the two inputs come from different
routing. The speedups are benchmarked under uniform routing, which touches more experts and so
implies the lower floor, while this model's own router is concentrated and implies the upper
one. The shipped width is crossed somewhere in the shaded band, and the measured speedup falls
from $2.29\times$ to $\kernelspeedup\times$ at its left edge and to $1.11\times$ at its right.}
\label{fig:floor}
\end{figure}

\paragraph{Validating the Floor.} Equation~\ref{eq:floor} makes a testable prediction about
the packed kernel. Compression should give a speedup while the floor sits below the width being
shipped, and stop once the floor rises above it. Figure~\ref{fig:floor} evaluates this over the
range at which the model is served. Specifically, the expert path holds $2.21$ to $2.29\times$ from $16$
to $128$ active positions, where the floor lies between $0.12$ and $1.14$ bits and therefore well
under the shipped width. It then falls to $\kernelspeedup\times$ at $256$ positions and
$1.11\times$ at $512$. The speedup falls where the floor rises, which is
the direction Equation~\ref{eq:floor} predicts.

The two curves do not share a routing convention. The
speedups are benchmarked under uniform routing, the floor under this model's own concentrated
router. The convention matters for the floor, which falls by $39\,\%$ at $256$ positions under
uniform routing, so we draw both curves and treat the crossing as a band. It has little effect
on the speedup. Re-benchmarking the same kernel with the expert pool sized to the measured
routing curve moves it by between $0.92$ and $1.11\times$, with no systematic direction. The sweep fixes the direction, not the canvas at which the crossing falls.

The target is $2$ bits rather than the
sub-one-bit width the autoregressive literature pursues, because below the floor further compression
gives no speedup. And the floor is a property of a model and a canvas rather than a
constant, so we recompute it for each deployment. \S\ref{sec:transfer} does that for a
second diffusion MoE and gets $\llfloor$ bits. We fix the budget from here on, so every bit
used in one place is taken from another, and we justify each component against the alternative
uses of the same bits.

\section{Activation Geometry of MoE Experts}
\label{sec:geometry}

\gateup{} reads a low-dimensional subspace shared by every expert in a layer. \downproj{}
reads one private to each expert and statistically indistinguishable from an unrelated random
subspace.

\begin{figure}[t]
\centering
\includegraphics[width=0.86\linewidth]{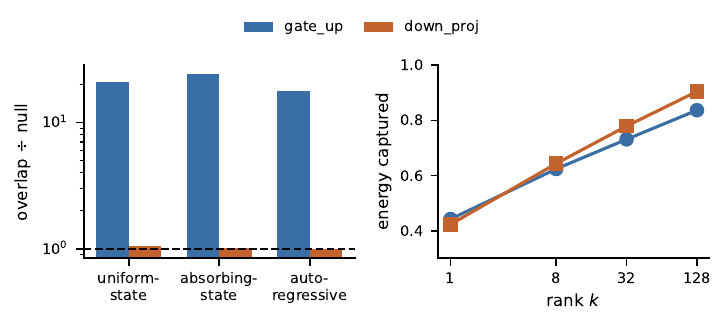}
\caption{The two matrices of a GLU expert have opposite activation geometry, and it is not a
difference in how much structure they carry. \emph{Left}: pairwise overlap between two experts'
activation subspaces, as a multiple of what two unrelated random subspaces of the same dimension
would show. \gateup{}'s layer-mean sits $17.9$--$24.2\times$ above that null; \downproj{} sits on it, in a
uniform-state diffusion MoE, an absorbing-state one \citep{zhu2025lladamoe} and an autoregressive
one. \emph{Right}: capture against rank, averaged over every profiled expert of every layer
($n{=}240$). The two are comparably concentrated, with \downproj{} slightly the more so, and
they differ in where that structure lives and not in how much of it there is.}
\label{fig:geometry}
\end{figure}

\subsection{Quantisation Objective}

Write $S_e = \mathbb{E}[x x^{\top}]$ for the activation second moment over the inputs expert $e$
receives, and $\delta_e = W_e - \widehat{W}_e$ for its quantisation error. The output error is
$\mathbb{E}\|\delta_e x\|^2 = \operatorname{Tr}(\delta_e S_e \delta_e^{\top})$, which
diagonalising $S_e$ turns into $\sum_i \lambda^{(e)}_i \|\delta_e u^{(e)}_i\|^2$. Error
grows in proportion to the activation energy of the direction it lands in. A
basis $B$ therefore helps only in so far as its leading subspace aligns with $S_e$'s, and with
$P_{B,k}$ the projector onto its top-$k$ directions,
\begin{equation}
C_e(B,k) \;=\; \frac{\operatorname{Tr}\!\big( P_{B,k}\, S_e\, P_{B,k} \big)}{\operatorname{Tr} S_e},
\qquad
\mathcal{L}_e \;\approx\; D_c\,\big(1 - C_e(B,k)\big)\operatorname{Tr} S_e ,
\label{eq:capture}
\end{equation}
with $D_c$ the coder's per-coefficient distortion. The design question is how much of $S_e$ a
basis captures and how many bits it needs, and the answer differs between the two expert
matrices.

\subsection{Shared and Private Activation Subspaces}

Every expert in a layer reads the same residual stream. Their \gateup{} second moments are
correspondingly alike. The cosine between an expert's $S_e$ and the layer mean is $0.886$
(median $0.963$), and the subspace is small, about $7$ effective directions. One per-layer basis of $22$ covers all
$128$ experts with room over, and because it is shared its storage divides by the expert count ($k\!\times\!d$ floats
against $128 \cdot n \cdot d$ weights, or $0.0000888k$ bits per weight). Most of its storage is
the coefficients, $0.00189$ bits per rank once weighted by the two tensors' sizes.

\downproj{} reads the post-GLU intermediate, and there the same statistic falls. The cosine
to the layer mean is $0.268$ (median $0.185$). A shared basis captures only $1.3$--$4.5\,\%$ of the activation energy of its busiest
experts, against $28$--$76\,\%$ for each expert's own. We compare against the natural null, the overlap $k/d$ that two
unrelated random subspaces of the same dimension would show. Measured against it, \downproj's
experts sit on the null (Table~\ref{tab:null}), so two experts' subspaces overlap no more than
two unrelated random draws would.

\subsection{The GLU as the Source of the Asymmetry}

The natural explanation is routing, since experts see different tokens and therefore different
inputs. To test this, we feed twelve experts identical inputs, which removes the router from
the comparison. Only \downproj{} can differ under that intervention. \gateup{}'s
input second moment is the same matrix for every expert by construction, since the expert's own
weights do not enter it. \downproj{}'s intermediates do depend on the expert's own \gateup{},
and they stay about as unrelated as they are under real routing. Routing is therefore not what
makes them private.

The cause, rather, is structural. \downproj{} consumes the intermediate its own \gateup{} has just
produced, so its input geometry forms per expert before any routing. No change to
routing or load balancing can remove that, and it should appear in any GLU-family MoE, a
prediction rather than an observation about one checkpoint. It holds on both further models we measure. In LLaDA-MoE, an absorbing-state diffusion MoE, and in OLMoE, an autoregressive one,
\downproj{} sits on the random-subspace null in every layer measured while \gateup{} sits
$15.7$--$24.5\times$ above it (Appendix~\ref{app:geometry}). Those two are measured on ordinary
C4 text in one forward pass, with no masking and no denoising trajectory, so the split is not an
artifact of the masked canvas our own second moments come from.

\section{\method}
\label{sec:method}

Section~\ref{sec:geometry} shows which directions each matrix reads. Each
answer implies a different treatment: a basis shared across the layer for \gateup, a private
basis per expert for \downproj, and a lattice code with no side information for what remains.
We derive the two bases and their storage. Section~\ref{sec:frontier} then shows what a fixed budget should hold: the private
\downproj{} basis, and nothing else. Every expert tensor is treated independently and nothing is fine-tuned.

\subsection{Setup and the Shared \gateup{} Basis}

Each row of an expert matrix is normalised and its norm stored exactly in bf16. The remaining
bits encode the unit direction. Almost all of a row's freedom is angular, so keeping the norm removes a nuisance parameter
for $16$ bits on a $2816$-long row. The normalised weights are then rotated by a Kronecker--Hadamard transform $R$ for
incoherence, following \citet{chee2023quip} and \citet{tseng2024quipsharp}. $R$ is orthogonal, so $XW^{\top} = (XR)(R^{\top}W)^{\top}$, and we apply it to activations once
per layer instead of storing it per expert.

\gateup{} then gets the top $22$ eigendirections of the step-0 activation second moment, shared
by the layer's $128$ experts, coefficients at $8$ bits, or $0.0625$ bits/weight, because a shared
basis divides its own storage by the expert count. We take the rank at which the captured energy plateaus; $22$, $28$ and $44$ are
indistinguishable at step $0$.
On its own it takes GSM8K from $75.23$ to $91.58$, but \S\ref{sec:frontier} puts the
bits elsewhere and the configuration we report carries no shared basis.

\subsection{The Private \downproj{} Basis}

We split off a rank-2 basis of each expert's own activation second moment and keep its
coefficients at 8 bits. The budget of Section~\ref{sec:budget} admits any rank up to
$10$, and Section~\ref{sec:frontier} shows the curve is flat across that range.

The treatment needs more bits because the structure is private, not because there is less of it.
Over every profiled expert, $32$ of \downproj's own directions capture $77.9\,\%$ of its
activation energy against \gateup's $73.1\,\%$. However, a private basis cannot be shared across the layer, so the same rank takes three times as
many bits, $0.00568$ bits/weight against $0.00189$ when weighted by
the two tensors' sizes. We ship rank $2$, capturing $46.7\,\%$.

\subsection{The Coder and the Budget}

The remainder is coded with the nested lattice $E_8/4E_8$ \citep{conway1999sphere}, in the
spirit of the $E_8$ codebook of \citet{tseng2024quipsharp}. $|E_8/4E_8| = 4^8$, so one $16$-bit
coset index codes eight weights, $2.000$ bits/weight exactly, no group scales and no zero
points, where a scalar quantiser at group $g$ adds $(16+b)/g$, or $0.141$ bits at $g=128$. The encoder enumerates the $65536$ coset representatives instead of rounding and shrinking,
which does not define a $2$-bit code at all
(Appendix~\ref{app:alts}). The coder is swappable. A trellis coder is
indistinguishable once the private \downproj{} basis is in, and far slower to encode.

\method{} uses $\methodbitsfull$ bits/weight. The budget of Section~\ref{sec:budget} is
$2.07$, set above the $\dgfloorcross$-bit floor, but the basis moves in steps of $0.0057$ bits
per rank and the admissible ranks are flat in accuracy, so the configuration we ship sits
$1.2\,\%$ under the floor rather than just above it. Appendix~\ref{app:budget} accounts for every component, including the
bases themselves. The side structures total $0.0227$ bits/weight.

\section{Experiments}
\label{sec:experiments}

\subsection{Experimental Setup}
\label{sec:setup}

\textbf{Model.} DiffusionGemma-26B-A4B: $30$ layers, $128$ experts of $1408\times2816$ and
$2816\times704$, top-$8$ routing.

\textbf{Tasks.} We score eight tasks in full: GSM8K \citep{cobbe2021gsm8k}, ARC-Challenge
\citep{clark2018arc}, MATH-500 \citep{hendrycks2021math,lightman2024verify}, MBPP
\citep{austin2021mbpp}, CRUXEval \citep{gu2024cruxeval}, HumanEval \citep{chen2021humaneval},
PIQA \citep{bisk2020piqa} and WinoGrande \citep{sakaguchi2020winogrande}, $164$ to $1838$ items
each. Every \method{} figure is the mean of three runs. The mixed-precision
baseline is also three; the others are single-run, and every cell gives its count.

\textbf{Calibration.} All calibration is $256$ prompts of C4 validation
\citep{raffel2020t5} at denoising step $0$,
never benchmark data. A $13$-gram shingle check \citep{brown2020gpt3} against every scored benchmark finds no
overlap. The positive control, calibrating on GSM8K's own test split, lights up $256$ items.

\textbf{Measurement.} Accuracy comes from simulated rounding, memory from exact accounting,
latency from the packed kernel over $30$ timed iterations after $10$ warm-up on an idle host
(Appendix~\ref{sec:limitations}).

\subsection{Ablation Study}

We start from the bare coder and add each component in turn, with C4 calibration throughout,
ending on the shipped configuration (Table~\ref{tab:ladder}). The two basis rows are
alternatives rather than a running total. Normalising, rotating and coding with $E_8$ loses $17.6$ points on GSM8K, a single
activation basis returns almost all of them whichever matrix it is applied to, and adding the second returns
nothing further. Almost all of that $17.6$ is termination rather than reasoning. The bare coder leaves $229$ of
$1319$ generations without a parseable answer, and among the generations that do parse it
scores $\parsedbare$ against dense's $\parseddense$. A basis restores termination, to
$\parsedours$ on the same measure, and what it repairs at two bits is the model's ability to
stop.

\begin{table}[htb]
\caption{Ablation on GSM8K, C4 calibration throughout, with seed counts. The two basis
rows are alternatives rather than a running total, and ``both bases'' carries the shared basis
at $k{=}22$ with a private one at $k{=}2$.}
\label{tab:ladder}
\centering\small
\begin{tabular}{lrr}
\toprule
rung & bits & GSM8K \\
\midrule
dense & 16 & 92.85\tiny{(3)} \\
+ normalise, rotate, $E_8$ & 2.011 & 75.23\tiny{(3)} \\
+ shared \gateup{} basis, $k{=}22$ & 2.053 & 91.58\tiny{(3)} \\
+ private \downproj{} basis, $k{=}7$ & 2.051 & 91.81\tiny{(3)} \\
both bases & 2.064 & 91.66\tiny{(3)} \\
both bases, trellis instead of $E_8$ & 2.064 & 91.86\tiny{(3)} \\
\method{} (private $k{=}2$ only) & 2.023 & 91.99\tiny{(3)} \\
\bottomrule
\end{tabular}

\end{table}

\subsection{Allocating the Bit Surplus}
\label{sec:frontier}

\method{} has one free parameter, the rank of each basis. We sweep it over the ranks the budget
of \S\ref{sec:budget} admits, reporting the two routes separately because a rank takes three
times as many bits on \downproj{} (Appendix~\ref{app:routes} gives both sweeps in full).

The private \downproj{} basis helps from the first rank. One private direction adds $0.006$
bits and takes GSM8K from
$\bareacc$ to $\dponek$, and every rank the budget admits lands within $\dpplateau$ points of
every other. In contrast, \gateup{} needs more rank before it helps. At rank $8$ it scores $\guworst$, below the
bare lattice, and the unparsed count rises with it, $320$ against the bare coder's $229$, so the
regression is the same termination failure and not lost reasoning. It matches the bare lattice near rank $11$, and is still climbing at the top of the budget, $89.11$ at rank
$16$ against $91.58$ at $22$. Once each route has the rank it needs the two land
within a point of each other. Below that they do not, and \gateup{} at rank $8$ is $25$ points
behind \downproj{} at rank $2$ for the same bits. We take \downproj{} at rank $2$, the lowest rank on the
plateau, at $2.023$ bits against \gateup{}'s best at $2.053$. Across three seeds the two routes sit $91.99$ against
$91.58$, inside a seed spread of $0.5$. Which one leads is task-dependent, and HumanEval
prefers the shared basis, $92.48$ against $90.04$, but at the top of the curve neither
leads by much. The gap is
at low rank, where the same bits make a $25$-point difference.

\subsection{Main Results}

\begin{table}[t]
\caption{Eight tasks, scored in full. Run counts in parentheses. Bold marks the best result
among the methods at or below $2.5$ bits.}
\label{tab:main}
\centering\scriptsize
\begin{tabular}{llrrrrrrrr}
\toprule
method & bits & GSM8K & ARC & MATH & MBPP & CRUX & HEval & PIQA & WinoG \\
\midrule
dense bf16 & 16 & 92.85\tiny{(3)} & 89.31\tiny{(3)} & 42.73\tiny{(3)} & 80.80\tiny{(3)} & 85.96\tiny{(3)} & 93.09\tiny{(3)} & 91.77\tiny{(3)} & 75.51\tiny{(3)} \\
GPTQ & 2.28 & 80.06\tiny{(1)} & 78.50\tiny{(1)} & 38.60\tiny{(1)} & 66.15\tiny{(1)} & 77.38\tiny{(1)} & 64.02\tiny{(1)} & 85.69\tiny{(1)} & 63.93\tiny{(1)} \\
GPTQ & 4.11 & 93.48\tiny{(1)} & 89.76\tiny{(1)} & 42.60\tiny{(1)} & 78.60\tiny{(1)} & 85.25\tiny{(1)} & 86.59\tiny{(1)} & 92.22\tiny{(1)} & 74.90\tiny{(1)} \\
QuIP\# (no fine-tune) & 2.13 & 88.70\tiny{(1)} & \textbf{88.82\tiny{(1)}} & \textbf{43.60\tiny{(1)}} & 70.04\tiny{(1)} & 81.88\tiny{(1)} & 81.71\tiny{(1)} & 89.50\tiny{(1)} & 68.11\tiny{(1)} \\
expert mixed precision & 2.28 & 91.08\tiny{(3)} & 85.55\tiny{(3)} & 41.93\tiny{(3)} & 76.65\tiny{(3)} & 80.08\tiny{(3)} & 85.17\tiny{(3)} & 84.66\tiny{(3)} & 69.06\tiny{(3)} \\
\method{} (ours) & \textbf{2.02} & \textbf{91.99\tiny{(3)}} & 87.12\tiny{(3)} & 43.33\tiny{(3)} & \textbf{79.38\tiny{(3)}} & \textbf{82.79\tiny{(3)}} & \textbf{90.04\tiny{(3)}} & \textbf{90.35\tiny{(3)}} & \textbf{71.85\tiny{(3)}} \\
\midrule
\emph{ours, \% below dense} &  & 0.9 & 2.5 & -1.4 & 1.8 & 3.7 & 3.3 & 1.5 & 4.8 \\
\bottomrule
\end{tabular}

\end{table}

We beat $2$-bit GPTQ on every task, by $\gptqlo$ to $\gptqhi$ points, and QuIP\# on
$\quipwins$ of $\quiptasks$ at $0.11$ fewer bits, by $\quipmean$ points on average and up to
$\quipbest$. We lose ARC and MATH-500 by $\quiplossa$ and $\quiplossb$. On MATH-500 our $\methodbits$-bit model matches the dense one,
and on GSM8K it is within $0.9\,\%$ of it. By the grading of \citet{lin2025qdllm}, seven of our eight tasks are negligible or moderate
and WinoGrande is the exception.

Expert mixed precision is the comparison most relevant to our argument, because it allocates extra bits
across experts where we allocate them within each expert. Scoring experts by their
measured routing and promoting the top $16$ of $128$ in each layer puts $\mixtraffic\,\%$ of
routed traffic at $3$ bits and the rest at $2$. The scoring is what does the work. Promoting a random
$16$ experts instead scores $\mixnull$ on GSM8K against $91.08$, so this is a real allocator
and not an arithmetic effect of mixing two widths. Allocating within an expert does better
still, on all $\mixtasks$ tasks, by $\mixmin$ to $\mixmax$ points, at $\mixbitgap$ fewer
bits.

One margin does not depend on that comparison being fair. Swapping the calibration corpus for
one drawn from GSM8K's own test prompts moves \method{} by $0.15$ points, inside its own seed
spread, where GPTQ moves $11.15$ and AWQ $12.21$ (Appendix~\ref{app:calib}). The scalar
baselines fit scales and zero points to the calibration activations. Our side information
carries no calibrated state.

\subsection{Transfer to a Second Diffusion MoE}
\label{sec:transfer}

We quantised LLaDA-MoE-7B-A1B \citep{zhu2025lladamoe}, an MoE diffusion LM with $64$ experts
per layer against DiffusionGemma's $128$, with the identical pipeline and calibration. On
a $500$-question GSM8K subset, one seed, dense scores $79.0\,\%$ and \method{} at $2.08$ bits
scores $72.4\,\%$, a drop of $8.4\,\%$ relative against $0.9\,\%$ on DiffusionGemma.
Equation~\ref{eq:floor} gives this model a floor of $\llfloor$ bits, so $2.08$ is below it,
where the extra compression is predicted to give no speedup, and the kernel agrees,
$\llspeedlo\times$ at $128$ positions and $\llspeed\times$ at $256$. It predicts latency, not
accuracy, and the accuracy loss comes from the quantiser.

\subsection{Memory and Speed}
\label{sec:memspeed}

We reduce the text weights from $\modelbf$ to $\modelq$\,GB,
$\modelratio\times$, and the expert tensors $\expertratio\times$.

The expert path runs $\kernelspeedup\times$ faster than bf16
at the $256$-position canvas this model denoises with (Figure~\ref{fig:floor}).
Expert matmuls are $46.3\,\%$ of decoder time, so $\kernelspeedup\times$ on that path bounds
the decoder at $1.25\times$. The rest of a step is attention, the router and the head, which
\S\ref{sec:budget} shows are compute-bound.

\section{Conclusion}

A GLU expert's two matrices read opposite activation geometry, \gateup{} a subspace shared by
its layer, \downproj{} one private to each expert. The GLU is responsible and not the router,
so it should hold in any GLU-family MoE, and it does in an autoregressive one. Designing to it
gives a $\methodbits$-bit quantiser that beats allocating $\mixbitgap$ more bits across experts.

\paragraph{Limitations.} Accuracy and speed are measured apart. Every accuracy figure comes
from simulated rounding, and every speedup is the packed expert kernel timed on its own, so
none of them is an end-to-end generation latency. The operating point also transfers less well
than the geometry does. On LLaDA-MoE, at a width below that model's own floor, the same
pipeline loses $8.4\,\%$ relative where it loses $0.9\,\%$ on DiffusionGemma
(\S\ref{sec:transfer}). Appendix~\ref{sec:limitations} gives these and the remaining
limitations in full.

\bibliographystyle{plainnat}
\bibliography{refs}

\appendix

\section{Activation Geometry Across Architectures}
\label{app:geometry}

Table~\ref{tab:null} gives the per-layer ranges behind Figure~\ref{fig:geometry}'s left panel,
with the models named. \downproj{} sits on the random-subspace null in every layer of all three.
\gateup{} sits well above it in all three.

\begin{table}[h]
\caption{Pairwise subspace overlap between two experts' activation second moments, as a
multiple of the random-subspace null $k/d$. \downproj{} sits on the null in every model and every layer
measured, while \gateup{} is $15.7$--$24.5\times$ above it, layer by layer. Two diffusion
formulations and one autoregressive model, so diffusion is not the cause.}
\label{tab:null}
\centering\footnotesize
\begin{tabular}{llrr}
\toprule
model & class & \gateup{} $\div$ null & \downproj{} $\div$ null \\
\midrule
DiffusionGemma-26B-A4B & uniform-state diffusion MoE & $21.0\times$ & $\sim\!1\times$ \\
LLaDA-MoE-7B-A1B \citep{zhu2025lladamoe} & absorbing-state diffusion MoE & $23.6$--$24.5\times$ & $1.001$--$1.032\times$ \\
OLMoE-1B-7B \citep{muennighoff2025olmoe} & \emph{autoregressive} MoE     & $15.7$--$19.9\times$ & $0.97$--$1.02\times$ \\
\bottomrule
\end{tabular}
\end{table}

\section{Detailed Bit Budget}
\label{app:budget}

Table~\ref{tab:budget} accounts for every component of the configuration we report, the bases
included, so the $\methodbitsfull$ figure can be checked line by line.

\begin{table}[htb]
\caption{Where the $\methodbitsfull$ bits go. Every side structure is counted, including the bases
themselves. The private \downproj{} basis is counted per expert. The shipped configuration
carries no shared basis.}
\label{tab:budget}
\centering
\begin{tabular}{lrr}
\toprule
component & \gateup{} & \downproj{} \\
\midrule
$E_8/4E_8$ lattice code, no side information & 2.00000 & 2.00000 \\
row norm, exact in bf16                      & 0.00568 & 0.02273 \\
private per-expert basis, $k{=}2$ at 8 bits  & --- & 0.03409 \\
\midrule
\textbf{total} & \textbf{2.00568} & \textbf{2.05682} \\
\bottomrule
\end{tabular}

\end{table}

\section{Calibration Robustness}
\label{app:calib}

Every method in the comparison is calibrated, so its accuracy may depend on the corpus it was
calibrated against. To measure that dependence, we swap the corpus and re-evaluate on GSM8K at
$2$ bits. The two
corpora are deliberately the extremes. C4 is held out and shares no $13$-gram with the
benchmark, while the left-hand column fits on the \emph{first $256$ questions of GSM8K's own
test split} --- questions only, no answers, but $19.4\,\%$ of the set being scored. That is
the arrangement Section~\ref{sec:setup} rules out for the main results, and it appears here because it is the most favourable calibration any of these methods could be given, so a
method that barely moves between the two is not being flattered by it.

\begin{center}
\begin{tabular}{lrrr}
\toprule
method & bits & GSM8K test prompts & C4 (held out) \\
\midrule
GPTQ ($g{=}128$) & 2.14 & $87.04$ & $75.89$ \quad(swing $11.15$) \\
AWQ             & 2.10 & $55.88$ & $43.67$ \quad(swing $12.21$) \\
\method{}       & 2.02 & $91.84$ & $91.99$ \quad\textbf{(swing $0.15$)} \\
\bottomrule
\end{tabular}
\end{center}

\textbf{Why the gap is structural.} The scalar baselines fit per-group scales and zero points to the calibration
activations, so a distribution shift moves every group's parameters, while our side
information is a subspace of the activation second moment and the code itself carries no
calibrated state.

\section{Limitations}
\label{sec:limitations}

\textbf{Measurement methodology.} The accuracy numbers come from simulated rounding and the
speed numbers from the packed kernel. Values are placed on the scheme's grid and written back in bf16 for evaluation, which
is exact for accuracy and says nothing about memory or time. The memory figures are exact
accounting and the latency figures are wall-clock on the CUDA implementation. No number mixes
the two.

\textbf{Baseline strength.} Our lattice baselines lower-bound the published methods they
resemble. QuIP\#, QTIP
and AQLM each finish with a block-wise distillation step, worth $0.71$ WikiText2 perplexity to
QuIP\# on Llama-2-13B at $2$ bits and up to $2.03$ on Llama-2-7B \citep{tseng2024quipsharp}, and
we run none. Our bare incoherence-processing-plus-lattice runs are a floor
on those methods, not reproductions of them.

\textbf{Denoising step.} Every activation second moment in this paper is measured at step
$0$, and every basis is fitted there and then held fixed for the whole trajectory. A denoising
trajectory visits a range of mask ratios, and we have not checked that the shared-versus-private
split or the effective ranks are stable across it. The end-to-end accuracies are the evidence
that a step-$0$ basis is good enough to deploy. They are not evidence that the geometry is
constant along the trajectory.

\textbf{Scope of generality.} The generality claim covers the geometry rather than the
operating point.
Section~\ref{sec:geometry} is measured on three architectures, but on two of them it is the
diagnostic statistic only. Applied end to end at $2$ bits to a model with a quarter the expert
parameters --- and below the floor Equation~\ref{eq:floor} gives for it --- the method loses
$8.4\,\%$ relative against $0.9\,\%$ on our own.

\textbf{Per-task variation.} One task, WinoGrande, exceeds the field's ``moderate'' band. Part
of that gap is output-format collapse rather than lost reasoning, but only part: the dense model
leaves $2$ of $1267$ generations unparsed and ours $10$, which is $0.7$ of the $3.7$ points. And the $2$-bit floor of
Section~\ref{sec:budget} is a formula rather than a constant. It moves with the canvas and with
the accelerator's ridge point, and we give it so it can be recomputed.

\section{Both Routes, Swept}
\label{app:routes}

Tables~\ref{tab:route-gu} and \ref{tab:route-dp} give the sweeps behind \S\ref{sec:frontier}.
The private route reaches its plateau at rank $1$; the shared route does not reach it until
rank $22$.

\begin{table}[t]
\begin{minipage}[t]{0.48\linewidth}
\centering\small
\caption{Surplus on \gateup{} (shared basis).}
\label{tab:route-gu}
\begin{tabular}{rrrr}
\toprule
rank $k$ & bits/weight & GSM8K & unparsed \\
\midrule
$0$ (no basis) & 2.0114 & 75.23 & 229 \\
$8$ & 2.0265 & 66.49 & 320 \\
$12$ & 2.0341 & 78.62$^{\dagger}$ & 133 \\
$16$ & 2.0417 & 89.11 & 32 \\
$22$ & 2.0530 & 91.58 & 5 \\
$32$ & 2.0720 & 91.30 & 3 \\
\bottomrule
\end{tabular}

\end{minipage}\hfill
\begin{minipage}[t]{0.48\linewidth}
\centering\small
\caption{Surplus on \downproj{} (private basis).}
\label{tab:route-dp}
\begin{tabular}{rrrr}
\toprule
rank $k$ & bits/weight & GSM8K & unparsed \\
\midrule
$0$ (no basis) & 2.0114 & 75.23 & 229 \\
$1$ & 2.0170 & 91.61 & 8 \\
$2$ & 2.0227 & 91.99 & 1 \\
$3$ & 2.0284 & 91.66$^{\dagger}$ & 1 \\
$4$ & 2.0341 & 90.95 & 12 \\
$7$ & 2.0511 & 91.81 & 0 \\
$12$ & 2.0795 & 91.76 & 0 \\
\bottomrule
\end{tabular}

\end{minipage}
\par\vspace{2pt}
{\small GSM8K, full test set, same protocol as Table~\ref{tab:main}. $^{\dagger}$ fewer than
three seeds. Each route is swept one rank past the $2.07$-bit budget, so the last row of each
table is outside it. The two tables are \emph{not} matched. A rank on one route has no
counterpart on the other.}
\end{table}

\section{Ablation Study on Design Alternatives}
\label{app:alts}

We evaluate five alternative designs. Each is a natural substitute for a component of
\method{}, and none matches it.

\emph{Rounding onto $E_8$ and shrinking into $V(4E_8)$.} It does not define a $2$-bit code.
The closed Voronoi cell is not a fundamental domain of the quotient, so $41.8\,\%$ of encoder
outputs share a coset with a second interior point and have no unique index. Enumerating the
coset representatives once and encoding to the nearest removes the ambiguity and is more
accurate besides, MSE $1.80$ against $2.06$.

\emph{Using the surplus on the coder rather than on geometry.} The frontier of
Section~\ref{sec:frontier} asks where a surplus should go between the two expert matrices.
It does not ask whether the surplus should go to geometry at all. An alternative is to use
the extra bits in the conventional way, on finer group scales.
Table~\ref{tab:surplus} holds that budget \emph{above} ours and uses it exactly that way.
Every configuration shown uses more bits than \method{} and every one is worse, including the best
of them at $2.14$ bits --- calibrated on the task's own prompts, which is the most favourable
setting we can give it --- which still gives up $4.95$ points to our $2.02$.

\begin{table}[h]
\caption{The surplus should go to geometry. Each row is the best configuration at that budget across
method and calibration. All are scalar quantisers with no activation basis, and all use more bits
than we do. GSM8K, same protocol as Table~\ref{tab:main}.}
\label{tab:surplus}
\centering\small
\begin{tabular}{llrr}
\toprule
how the budget is spent & coder & bits & GSM8K \\
\midrule
\textbf{activation geometry (ours)} & $E_8/4E_8$ & \textbf{2.023} & \textbf{91.99} \\
\midrule
finer group scales & GPTQ (task) & 2.102 & 84.08 \\
finer group scales & GPTQ (task) & 2.141 & 87.04 \\
finer group scales & round-to-nearest & 2.156 & 68.99 \\
finer group scales & round-to-nearest & 2.250 & 39.73 \\
finer group scales & GPTQ (C4) & 2.281 & 80.06 \\
\bottomrule
\end{tabular}

\end{table}

\emph{Reallocating precision instead of adding it.} Rather than using surplus bits on a few
protected directions, one can give every direction precision proportional to $\sqrt{\lambda}$
--- reverse water-filling --- by whitening before coding. This is measurably worse at every
strength we tried, and the reason is structural. The rotation that makes the residual codeable
is the same operation that makes it isotropic, and reallocation requires precisely the
anisotropy that the rotation removes. A per-channel diagonal, the sharpest form of it, loses
$18$ points on GSM8K.

\emph{A shared basis for \downproj.} It captures $1.3$--$4.5\,\%$ of the activation energy of
the busiest experts against $28$--$76\,\%$ for each expert's own, and out of sample a private
basis wins on $344$ of $344$ (layer, expert) pairs.

\emph{A per-expert rotation instead of a basis.} The nearest Kronecker product to each expert's
second moment captures $9$--$26\,\%$ of $\|H_e\|_F^2$, and at matched cost whitens less well
than a plain diagonal.

\end{document}